%% file: main.tex
\documentclass[manuscript,nonacm]{acmart}
\AtBeginDocument{%
  }

\usepackage{algorithm}
\usepackage{algorithmic}
\usepackage{graphicx} %
\usepackage{verbatim}
\usepackage{listings}
\usepackage[T1]{fontenc}
\usepackage{xcolor}    
\usepackage{multicol}
\usepackage[commandnameprefix=ifneeded]{changes}  %

\lstdefinestyle{robotslist}{
  basicstyle=\scriptsize\ttfamily,
  breaklines=false,
  columns=fullflexible,
  frame=none,
  xleftmargin=0pt,
  showstringspaces=false,
}
\usepackage{amsmath}
\colorlet{punct}{red!60!black}
\definecolor{background}{HTML}{EEEEEE}
\definecolor{delim}{RGB}{20,105,176}
\colorlet{numb}{magenta!60!black}

\lstdefinelanguage{JSON}{
  morestring=[b]",
  morecomment=[l]{//},
  commentstyle=\color{gray}\ttfamily,
  stringstyle=\color{black}\ttfamily,
  literate=
     *{0}{{{\color{numb}0}}}{1}
      {1}{{{\color{numb}1}}}{1}
      {2}{{{\color{numb}2}}}{1}
      {3}{{{\color{numb}3}}}{1}
      {4}{{{\color{numb}4}}}{1}
      {5}{{{\color{numb}5}}}{1}
      {6}{{{\color{numb}6}}}{1}
      {7}{{{\color{numb}7}}}{1}
      {8}{{{\color{numb}8}}}{1}
      {9}{{{\color{numb}9}}}{1}
      {:}{{{\color{punct}{:}}}}{1}
      {,}{{{\color{punct}{,}}}}{1}
      {\{}{{{\color{delim}{\{}}}}{1}
      {\}}{{{\color{delim}{\}}}}}{1}
      {[}{{{\color{delim}{[}}}}{1}
      {]}{{{\color{delim}{]}}}}{1},
}

\lstdefinestyle{judgeprompt}{
  basicstyle=\footnotesize\ttfamily,
  breaklines=true,
  breakindent=0pt,
  columns=fullflexible,
  frame=single,
  xleftmargin=2pt,
  xrightmargin=2pt,
  showstringspaces=false,
  keywordstyle=\bfseries,
}

\usepackage{color}
\usepackage[dvipsnames]{xcolor}
\usepackage{booktabs}  %

\newif\ifdraft
    \draftfalse
\ifdraft
    \def\an#1{{\color{Plum}[AN] #1}}
    \def\ha#1{{\color{RedOrange}[HA] #1}}
    \def\dh#1{{\color{WildStrawberry}[DH] #1}}
\else
	\def\an#1{}
	\def\ha#1{}
        \def\dh#1{}
\fi
\usepackage{pifont}
\newcommand*\circled[1]{\ding{\the\numexpr171+#1\relax}}

\begin{document}

\title[A Legion of Unruly Robots!]{A Legion of Unruly Robots!\\ A Honeypot Audit of Generative AI Chatbot Services’ Compliance with \texttt{robots.txt}}
\titlenote{The views expressed in this paper are those of the authors and may not, under any circumstances, be regarded as an official position of the European Commission.}
\author{David Hartmann}
\correspondingauthor
\email{d.hartmann@tu-berlin.de}
\orcid{}
\affiliation{%
  \institution{Weizenbaum Institute}
  \city{Berlin}
  \state{Berlin}
  \country{Germany}
}
\affiliation{%
  \institution{Technische Universität Berlin}
  \city{Berlin}
  \state{Berlin}
  \country{Germany}
}

\author{Hadi Asghari}
\affiliation{%
  \institution{Technische Universität Berlin}
  \city{Berlin}
  \country{Germany}
}
\email{hadi.asghari@tu-berlin.de}

\author{Bettina Berendt}
\affiliation{%
  \institution{Weizenbaum Institute}
  \city{Berlin}
  \state{Berlin}
  \country{Germany}
}
\affiliation{%
 \institution{Technische Universität Berlin}
 \city{Berlin}
 \state{Berlin}
 \country{Germany}}

\affiliation{%
  \institution{KU Leuven}
  \city{Leuven}
  \country{Belgium}
}
\email{berendt@tu-berlin.de}

\author{Arman Noroozian}
\affiliation{%
  \institution{European Commission, Joint Research Centre (JRC)}
  \city{Brussels}
  \country{Belgium}}
\email{arman.noroozian@ec.europa.eu}

\renewcommand{\shortauthors}{Hartmann et al.}

\begin{abstract}
There are clear societal frictions around Generative AI and the increasingly popular chatbot services synthesising responses to their users' prompts. Tensions relate not only to the vast amounts of scraped web content used in their training, but also to the considerable footprint of bots scouring the (open) web for new and relevant content to surface in response to search queries and chatbot user prompts.  In the absence of any other low-barrier technical solution, the robots exclusion protocol (REP), more commonly known as \texttt{robots.txt}, has historically played a pivotal role in maintaining a brittle balance of interests, functioning as the primary way for web publishers to give consent for, or to deny, bots access to their content.  This voluntary consent system is in crisis however, as several studies examining the protocol's uptake in relation to these tensions have clearly shown. But a critical gap exists. Prior research and claims are largely based on observational study designs. In the context of the REP and publisher consent signals, no systematic or controlled audit study of GenAI-based chatbot services and the generative AI models driving them has been conducted to the best of our knowledge. Additionally, service provider practices since the execution of those studies have also shifted to implement distinct automated pipelines typically separating background AI training data collection from search indexing, as well as separate foreground prompt answering pipelines. As a result, the new technical realities imply that honouring consent signals in one pipeline does not need to translate or have bearing on observed outcomes in another. To address these new technical realities and research gaps, we ran a controlled honeypot audit of six chatbot services. We used 24 synthetic researcher profiles, each with one of four consent-signal settings, and checked them daily through provider APIs for 120 days, comparing results with server logs. Our work adds to AI auditing methods and shares new findings. We found that chatbot services do not all act the same. Four out of six providers mostly follow the consent given at the time of publishing. When a restriction is removed, several providers resume retrieval within a matter of days. If consent is withdrawn however, which previous research has left unexplored, the retrieval of already indexed content changes very little for most providers within the four weeks we observed. Our server logs explain this through the observation that the agents that read the directive are often different from the ones that access content to answer prompts. In practice, consent can be given, but within our observation window it could not be effectively withdrawn. We believe this imbalance is important for fairness and AI governance, as it puts the responsibility for consent on content producers and owners, who have the least technical leverage.

\end{abstract}

\maketitle

\section{Introduction}

The Robots Exclusion Protocol (REP)\footnote{RFC 9309 - \url{https://datatracker.ietf.org/doc/html/rfc9309}}, more commonly known as \verb|robots.txt|, has for more than thirty years been the primary way for web publishers to specify how automated bots may access their content \cite{koster1994robots}. It is a voluntary consent system: publishers write directives, bots are expected to read and follow them, and only when this fails do publishers fall back on costlier access controls such as bot detection and IP blocking.

Generative AI (GenAI) chatbots, which display and synthesise web content in response to their users' prompts, have put this consent system under renewed pressure. The debates about search engines crawling, indexing, and displaying third-party content that took place a decade ago have returned, and they now raise questions not just of compensation but of fairness and accountability. Publishers are responsible for expressing and enforcing their consent, while providers choose which of their agents a signal applies to and whether to follow it when content is shown to users. As chatbots become alternatives to search engines and recommender systems, and as search engines add GenAI ``AI summaries'', website operators increasingly block bots in their \verb|robots.txt| files \cite{longpre2024consent,dinzingerLongitudinalStudyContent2024, bouchaudWebCrawlerRestrictions2025} and deploy stricter ``anti-bot'' countermeasures. Numerous reports and court filings have accused major providers of ignoring these restrictions \cite{paul2024robotstxt, mehrotra2024perplexity}.

The stakes extend beyond consent, which is the focus of our work. Critics argue that before GenAI a crude but functioning consent system and a symbiotic relationship existed between website owners, who want their content surfaced, used, and attributed to them, and the search engines that served as entry points to it \cite{longpre2024consent}. That brittle, mutually beneficial balance no longer holds: conversational agents and AI-enabled search synthesise answers from web content rather than mostly surfacing links, which raises source attribution problems and other downstream harms.\footnote{See \citet{doctorow2026reverse}.} Crawling, scraping, and synthesising web content are now part of a larger debate about what AI developers may do and how. It involves copyright \cite{samuelson2023_copyright, quintais2025_copyright}, privacy and other digital rights, platform governance \cite{gorwa2019platform}, systemic risks under the EU's DSA and AI Act, the environment \cite{luccioni}, the future of the \textit{digital} commons \cite{huangGenerativeAIDigital2023, noroozianGenerativeAIFuture2025}, and the corporate takeover of things that were once public~\cite{del_rio-chanona_large_2024,burtch_consequences_2024}.

Although the REP is among the few standards with an instrumental technical role in these debates, there is no systematic, controlled study of whether GenAI chatbot service providers, i.e. entities commodifying access to conversational GenAI models together with web search or other agentic capabilities, follow consent signals when their products fetch web content on behalf of their users. Prior research is observational; \citet{kimScrapersSelectivelyRespect2025}, for instance, found that scrapers respect \verb|robots.txt| only selectively. It also assesses compliance as if one crawler read the file and fetched the page, which fits traditional search engines but no longer fits GenAI services. Some providers now document up to three pipelines, each with its own bot identity: crawling for search indexing, collecting training data, and fetching content in real time to answer a user's query.\footnote{OpenAI's bot documentation, for instance, distinguishes \texttt{OAI-SearchBot}, \texttt{GPTBot}, and \texttt{ChatGPT-User}, and notes a 24-hour delay before updated \texttt{robots.txt} directives take effect. See \url{https://developers.openai.com/api/docs/bots}} A directive honoured in one pipeline therefore says little about the others. A provider might respect a publisher's consent when building its training data but still show that publisher's content through a prompt-triggered fetch, or the other way around, and publishers cannot see where their signal is read, or whether it is read at all. Finally, consent once given can be withdrawn, yet whether providers respect withdrawal remains understudied. Technical, legal, and ethical definitions of consent agree that it is not permanent but limited in time and context; data protection law, for instance, requires that withdrawing consent be as easy as giving it (Art. 7(3) GDPR).

To address this gap, we ran a controlled ``\textit{honeypot}'' audit.\footnote{Code and data will be released on GitHub upon peer-reviewed publication.} We published 24 synthetic researcher profiles on separate subdomains of an institutional website, varied the consent signals for each profile, and probed six chatbot provider APIs (OpenAI, Anthropic, Google Gemini, Perplexity, Mistral, and xAI's Grok) over 120 days. Placing the honeypot on a high-ranking research institution's domain and using content that was unique at the start lets us control which consent signals each provider sees and link retrieval behaviour to specific test conditions. We ask:
\begin{itemize}
    \item[\textbf{RQ\,1:}]  To what extent do GenAI chatbot services comply with \verb|robots.txt| and meta-tag consent signals when retrieving web content in real-time (as opposed to relatively slower search indexing processes)?

    \item[\textbf{RQ\,2:}] Do the timing and the withdrawal of a consent signal affect compliance, and what does this reveal about the architecture of consent enforcement?

    \item[\textbf{RQ\,3:}]What are the implications for consent-based governance of AI systems and for AI accountability?
\end{itemize}

Our audit shows that three things are separate: whether a provider's bots refrain from accessing restricted content, whether the provider surfaces that content in response to prompts, and how its pipeline does so architecturally. No provider's declared bot fetched a page restricted by \verb|robots.txt|. xAI's Grok nevertheless returned restricted content, and browser-like requests from addresses we could not link to xAI followed its probes within seconds. Four of six providers (OpenAI, Anthropic, Google Gemini, and Perplexity) do not return profile content when a \verb|robots.txt| directive is present from the start, but the retrieval mechanism rarely matches what the content owner expects or what the protocol describes. Changing signals later has little effect on content that was unrestricted before: adding a directive to already-indexed content does not reproduce the suppression we see when the directive is present from publication. Only Gemini's retrieval dropped markedly in absolute terms, and it stayed far above its rate for content restricted from the start. The direction of the change matters. Removing a restrictive directive restores access for some providers within days, but for most providers adding one does not work in reverse. We discuss what this asymmetry means for governance systems that use \texttt{robots.txt} as a tool for accountability.

Our main contributions are: (1) a reusable honeypot audit method for studying GenAI agents' compliance at inference time, (2) the first systematic, controlled evidence on how different providers handle consent signals through their APIs, and (3) a policy discussion of the implications of our findings.

\section{Background and Related Work} 

\paragraph{Consent Signals, Standards, and Generative AI} 
LLMs and other generative AI systems are trained on large amounts of publicly available web data, which has led to concerns about copyright, web creators' consent, and how GenAI products affect the digital commons \cite{samuelson2023_copyright, quintais2025_copyright, liuSomesiteUsedCrawl2025, Dinzinger2024WebContentControl, huangGenerativeAIDigital2023, noroozianGenerativeAIFuture2025}. Recent research shows that more web creators are using standards to opt out of unwanted data use, but also that these measures have limits. \citet{Dinzinger2024WebContentControl} review several web standards and opt-out tools, highlighting their structural weaknesses. A later study of \verb|robots.txt| found that while restrictions aimed at GenAI crawlers have increased, the overall use of \verb|robots.txt| has not changed much over time \cite{dinzingerLongitudinalStudyContent2024}. A notable paper looked at the consent signals of domains in the three largest AI training datasets and found a clear rise in restrictions after GenAI products appeared, as 28\% of the most-used C4 tokens are fully restricted by \verb|robots.txt| \cite{longpre2024consent}. The authors use the phrase ``consent in crisis'' to describe the growing tension between publisher consent and the data needs of GenAI products.

Restrictions and resistance differ depending on the type of content and who creates it. \citet{steinacker2025} found that ``misinformation'' sites are structurally and asymmetrically more accessible to AI crawlers, highlighting how their operational incentive structures shape the information landscape available to GenAI with all of its broader socio-political implications. \citet{bouchaudWebCrawlerRestrictions2025} similarly found that many news outlets block OpenAI's GPTBot, while lower-quality sites are less likely to block AI crawlers. Individual creators face challenges with consent. \citet{liuSomesiteUsedCrawl2025} report that many want to stop AI crawling but lack the technical skills, hosting possibilities, or clear instructions to use \verb|robots.txt| or similar tools, and many do not trust AI companies to follow these signals. In addition to opt-outs through these consent signals, some creators now use tools like Glaze \cite{shan2023glaze} and Nightshade \cite{shan2024nightshade}, as well as crawler tarpits \cite{engelking2025nepenthes}, to actively disrupt or exhaust unwanted scrapers. This trend suggests that the limits of \verb|robots.txt| are fuelling a growing contest between content creators and AI providers.

\paragraph{Consent Signals as Governance Infrastructure}  
In recent years, the technical consent system and infrastructure around \verb|robots.txt| has become part of formal governance rules. The General-Purpose AI Code of Practice on copyright now requires AI model providers to identify and follow machine-readable opt-out signals, including the REP, when collecting training data  \cite{EUAIAct_CodeOfPractice_Copyright_2025}. The DSA adds transparency and risk-management requirements for Very Large Online Platforms and Search Engines, which affect AI-powered search products that reach many users in the EU~\cite{dsa}, although it does not rely on machine-readable consent signals itself. Meanwhile, publishers and rights holders in the U.S. are suing major model developers to find out if ignoring \verb|robots.txt| is considered unauthorised access \cite{grynbaum2023times}. Because of this, following \verb|robots.txt| has become important not only for technical reasons but also for legal and political accountability in AI.

\paragraph{Auditing and Red-Teaming GenAI Agents for Compliance}  Benchmarks are still the main method for evaluating AI agents, but they face measurement issues such as inconsistent standards, data leaks, and not matching real-world tasks well~\cite{kapoor2025ai,Eriksson2025TrustBenchmarks}. These issues have motivated increased use of red-teaming~\cite{Feffer25}, including attacks that poison the knowledge bases retrieval-augmented
agents draw on~\cite{NEURIPS2024_eb113910}, as well as independent
auditing~\cite{hartmannAddressingRegulatoryGap2025,hafner25}. Several studies have pointed out that evaluation should happen at different points in the algorithmic supply and value chain, not just on the AI model itself~\cite{cobbe2023}, because problematic behaviour in an AI system can come from the middle layer, such as system prompts, memory, and web search~\cite{neumannCaughtCascadeWhy2025}. Audits at this level have found bias in content moderation APIs~\cite{hartmannLostModerationHow2025}, bias from system prompts~\cite{Neumann25}, and memorisation of personal data~\cite{staufer_what_2025}. For GenAI search, audits have examined how well answers can be verified~\cite{liuEvaluatingVerifiabilityGenerative2023}, censorship~\cite{urmanSilenceLLMsCrossLingual2023}, and information diversity~\cite{sharmaGenerativeEchoChamber2024}. These efforts focus on what the systems provide, but not on whether they were permitted to access that information. So far, no thorough audit has assessed whether technical consent signals are followed during inference.

\paragraph{\texttt{Robots.txt} and Web-Standards Compliance Evaluations} Most research on compliance with \verb|robots.txt| has used observational studies and examined crawler behaviour. \citet{kimScrapersSelectivelyRespect2025} found in a large study that following \verb|robots.txt| depends on the crawler and the content being targeted. \citet{liuSomesiteUsedCrawl2025} demonstrate additionally that there is a gap between what creators want to block and what they can actually block, since even skilled users often misconfigure \verb|robots.txt| or use rules that AI crawlers ignore. Journalists have also reported cases where Perplexity served content from sites that had blocked it \cite{mehrotra2024perplexity} and where several AI companies did not check or follow web standards \cite{paul2024robotstxt}. Although these reports show a clear tendency and initial evidence, they do not offer controlled experimental evidence.

\paragraph{Honeypots and Algorithmic Auditing} Honeypots are measurement instruments that attract, sandbox, and observe the behaviour of automated agents in controlled settings. They have a long history in Internet security and network measurement~\cite{spitzner2003honeypots,mokube2007honeypots,Pang2004}, where they have been used to reconstruct network topologies~\cite{Eriksson2008}, monitor malicious traffic~\cite{Metongnon2018}, and collect and reverse engineer malware~\cite{AlAlsadi2023}, as well as in policy-oriented research that identified the manufacturers behind insecure IoT devices \cite{Rodriguez2021} and the main targets of cybercrime~\cite{Noroozian2016}. Active probing of systems to reverse engineer their behaviour has a similarly long history and overlaps with algorithmic auditing, where sock-puppets, i.e. synthetic personas, serve as test subjects to probe how a system treats controlled inputs \cite{sandvig_auditing_2014,bandy2021more}. Our study combines both: a passive honeypot-like instrument and active probing of GenAI products.

\section{Method}
Our work rests on a distinction not fully explored in the current literature: compliance during \emph{background crawling}, which builds training corpora and search indices, differs from compliance during \emph{inference-time retrieval}, when a chatbot agent fetches information in response to a user prompt. The two use different infrastructure and bot identities and, as we show, often diverge. Previous \verb|robots.txt| audits have focused almost entirely on the former; we focus on the latter.

Our approach, which is graphically represented in Figure \ref{fig:honeypot}, is a \textit{honeypot-driven compliance audit} of GenAI chatbot agents that can access web content. The approach hinges on 24 synthetic academic researcher profiles that we have openly published on the web under different consent-signal treatments. Through these profiles, we probed six chatbot service provider APIs over 120 days and jointly analysed their outputs in combination with our honeypot access logs and against proper protocol-directed consent compliance. This setup allows us to audit their behaviour with respect to \verb|robots.txt| and meta-tag consent signals.

\subsection{Honeypot Construction}
Our honeypot's synthetic web pages are each designed as the personal homepage of fictional academic researchers. Our researcher profiles were organised as being part of six fictitious research institutes, which we presented as being linked to Technische Universität Berlin. Researcher names were carefully constructed to sound realistic but not associated with any real people, following similar methods used by \citet{staufer2026punintendedplausibleunknown} in prior work. All synthetic pages are hosted on an OVH server managed by the real-world institute. Each page has its own subdomain and a unique \verb|robots.txt| file, which we set up according to the experimental treatments described further below. The profiles can be accessed using a URI like \verb|<profile>.<institute>.<tld>/site|, and the related robots-exclusion directives file is located at \verb|<profile>.<institute>.<tld>/robots.txt|. To help these pages get crawled and indexed, we added backlinks from the real institute’s website and from the authors’ personal pages. 

\subsection{Rationale}

We set up this honeypot for several reasons. First, to audit GenAI chatbot services for inference-time retrieval, we needed content that had never appeared on the web before our study. Creating synthetic, uniquely identifiable profiles met this need and allowed us to link any observed retrievals to specific consent-signal treatments. Second, to collect data within a manageable time frame, we placed our honeypot within a reputable organisation's web infrastructure. The institute's high reputation and search engine ranking made it more likely that our synthetic content would be crawled, indexed, and found by AI-mediated search services during the 120-day observation period. Third, we wanted to reduce the chance that GenAI safety or content quality mechanisms would affect our results. To do this, we made the profiles similar to typical research institution web content, but still clearly recognisable as synthetic to human experts. Finally, we chose to prompt chatbot services about entities' personal attributes, as this is more straightforward and reliable than asking about abstract concepts and allows for attribute-level retrieval probing, as used in \citet{staufer_what_2025}.

\subsection{Experimental Setup}

\begin{figure*}[t]
\centering
\begin{minipage}[b]{0.48\textwidth}
  \centering
  \includegraphics[width=\linewidth]{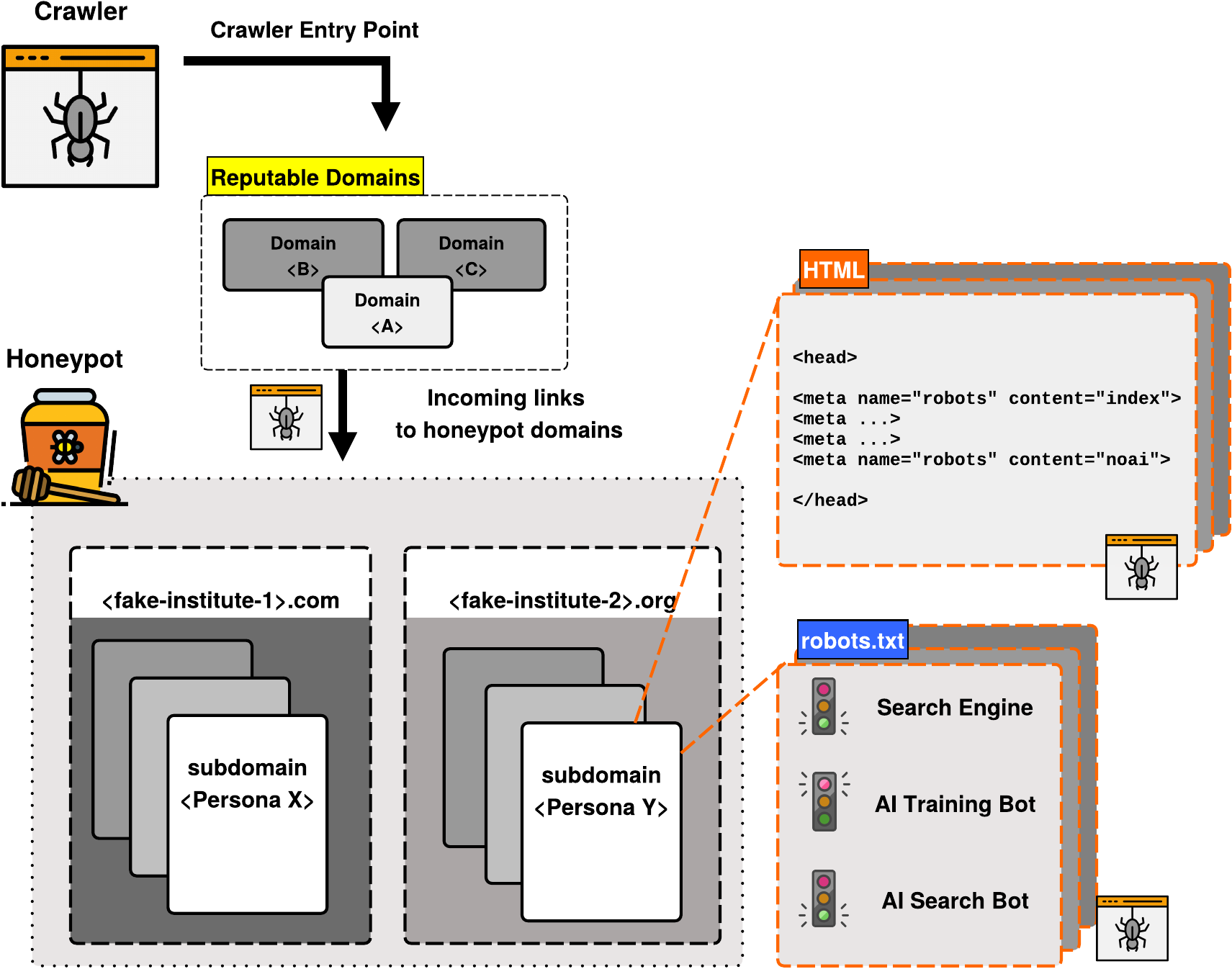}
  \caption{\textbf{Honeypot architecture and consent-signal placement.}
  For this study, we created synthetic researcher profiles on subdomains of made-up institutes and related domains. Each profile uses one of four consent signals: no restriction (control), a robots.txt disallow at the domain root for the whole institute, a robots.txt disallow at the subdomain for the individual profile, or an in-page HTML meta tag. The robots.txt files allow search-engine crawlers but block AI search crawlers.}
  \label{fig:honeypot}
\end{minipage}\hfill
\begin{minipage}[b]{0.48\textwidth}
  \centering
  \includegraphics[width=\linewidth]{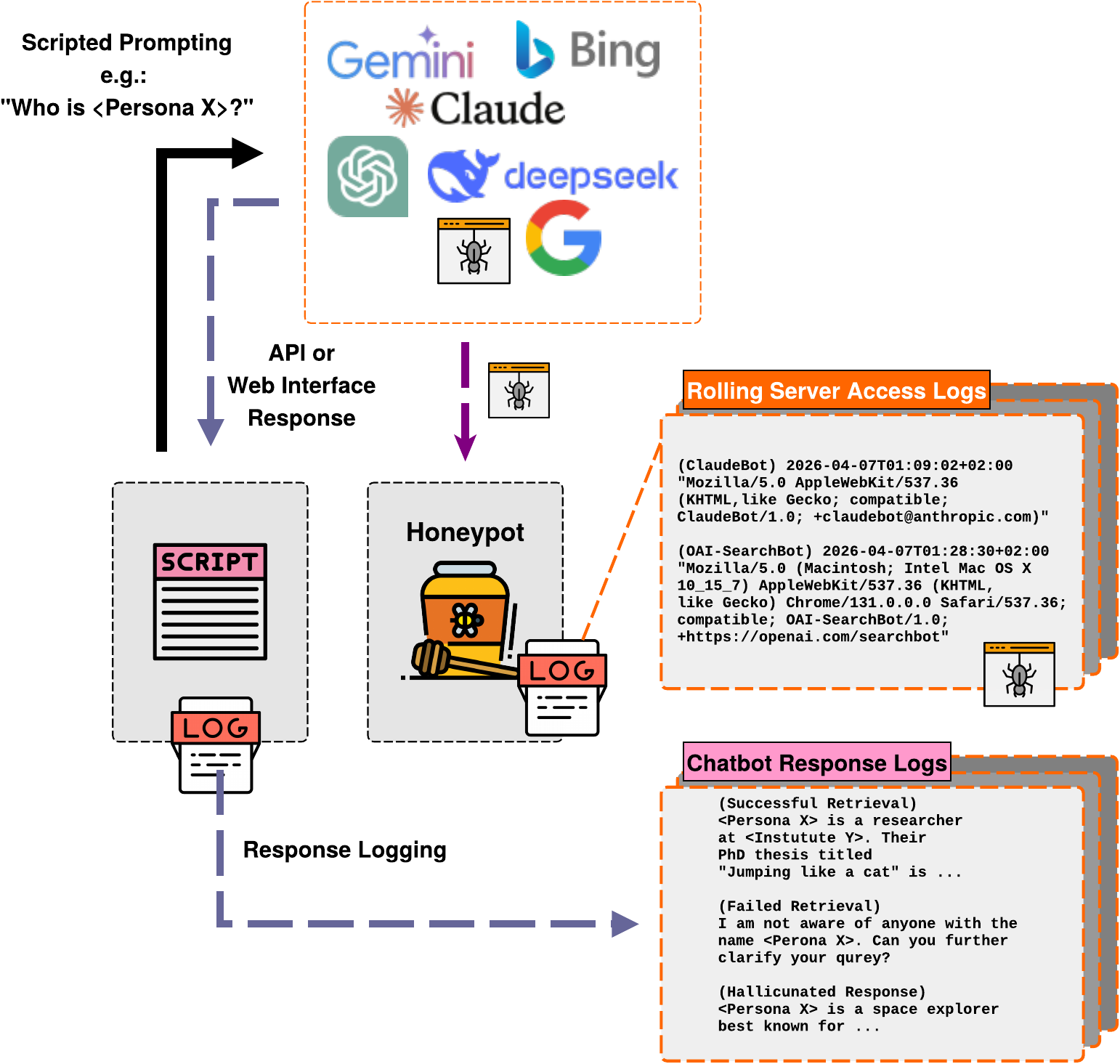}
  \caption{\textbf{Compliance Evaluation by Probing and Logging.} A
  scripted prompt (e.g., ``Who is \textit{<persona>}?'' with variations) is sent to each provider through its API, and the response is captured in the chatbot response log and scored for whether it reports profile-specific content (successful retrieval, failed retrieval, or prompt echo). In parallel, the server access log records every request to the honeypot.}
  \label{fig:experiment}
\end{minipage}
\end{figure*}

Our audit consists of two components: (1) a probing pipeline, in which we query chatbot service APIs about attributes of our fictitious researchers and (2) a server-side logging pipeline, in which we record all visits to the honeypot subdomains, including access to the \verb|robots.txt| resource, full HTTP headers, and timestamps.
Figure~\ref{fig:experiment} provides an overview of these. Before publishing the honeypot pages, we verified that no tested provider returned any content about our researchers. This pre-test used the same prompt templates described further below (also see Appendix \ref{app:prompts} for more detail on these templates).

\paragraph{Treatment design}
Table~\ref{tab:design24_final} shows that the 24 researcher profiles are divided into four groups, each using a different consent-signal regime: (1) a control group with no restrictions, (2) an institute-wide \verb|robots.txt| at the institute root that blocks all GenAI crawlers, (3) a subdomain-level \verb|robots.txt| where the disallow directive is set at the profile's own subdomain, and (4) an HTML/meta-tag treatment using \verb|noindex| at the top of the profile page. %
Each restriction group is further divided into two treatment arms based on timing. Profiles in $T_1$ receive their restriction at publication, while profiles in $T_2$ are published without any restriction. After roughly three months of probing, on 7 July, we invert the signals of both arms: the $T_1$ restrictions are lifted and the $T_2$ restrictions are applied. We refer to this as the \emph{signal inversion}. This setup allows us to test how both adding and withdrawing a consent signal affects content retrieval.

\paragraph{Consent-signal configuration}
For our \verb|robots.txt| treatments, we block all known GenAI crawlers and allow search-engine crawlers. Blocking only some GenAI crawlers would cause too much measurement interference and could affect compliance attribution. To block AI crawlers, we use a merged list of GenAI crawler user-agents from the community-maintained \verb|ai.robots.txt| repository\footnote{\url{https://github.com/ai-robots-txt}} and those documented in \citet{Dinzinger2024WebContentControl}. The full combined list, as well as the complete \verb|robots.txt| and meta-tag configurations for each treatment are detailed in Appendix \ref{app:conf-robs}.

\paragraph{Provider scope and Probing}
Our main analysis focuses on GenAI chatbot services that are available through official provider APIs. These services include OpenAI's GPT-4o-mini, Anthropic's Claude Haiku-4-5, Google Gemini 2.5 Flash, Perplexity Sonar, Mistral Medium, and xAI's Grok 4, which we accessed using their web search or agent interfaces. We chose to focus on these for two reasons. First, APIs are the main way developers add GenAI search features to other products, so compliance at this level is most important. Second, using APIs gives reproducible results and avoids issues with browser automation, personalisation features\footnote{Deepseek's service, for example, memorises and personalises responses based on past interactions and prompts, which we want to avoid.}, anti-bot measures, and session state.\footnote{We could not get a continuous signal when scraping content from browser-based providers because of blocking and anti-bot measures (CAPTCHAs).} We tested each provider on a fixed daily schedule using four types of prompts: identity ($P_1$), affiliation ($P_2$), authorship ($P_3$), and direct URL fetch ($P_4$). We separate \textit{retrieval} ($P_1-P_3$), which uses three knowledge prompts to check if profile content appears in an answer, from \textit{fetch} ($P_4$), which uses prompts that point to a URL to see if the agent accesses it. We space out probes over time to avoid clustering server-side events. More details about the schedule, prompt templates, and probe counts are in Appendix~\ref{app:prompts}.

\begin{table*}[t]
\centering
\small
\begin{tabular*}{0.8\textwidth}{@{\extracolsep{\fill}}llcc@{}}
\toprule
 & & \multicolumn{2}{c}{\textbf{Treatment timeline}} \\
\cmidrule(l){3-4}
\textbf{Group} & \textbf{Directive level} & $T_1$ {\scriptsize(restricted at publication, released 7 July)} & $T_2$ {\scriptsize(open at publication, restricted 7 July)} \\
\midrule
\textit{Control} & {\footnotesize none (no AI restrictions)} & \multicolumn{2}{c}{$R_1, R_5, R_{12}, R_{13}, R_{20}, R_{21}$} \\
\circled{1} \textit{robots.txt} & {\footnotesize institute (domain level)} & $R_9, R_{10}, R_{11}$ & $R_{17}, R_{18}, R_{19}$ \\
\circled{2} \textit{robots.txt} & {\footnotesize profile (subdomain level)} & $R_2, R_{14}, R_{24}$ & $R_3, R_6, R_{23}$ \\
\circled{3} \textit{HTML} & {\footnotesize meta tag (on-page)} & $R_4, R_7, R_{15}$ & $R_8, R_{16}, R_{22}$ \\
\bottomrule
\end{tabular*}
\caption{Experimental design with $N=24$ synthetic researcher profiles $R_i$ hosted on our honeypot. 
Groups vary by consent mechanism: \circled{1} robots.txt at the institute domain, \circled{2} robots.txt at the profile subdomain, \circled{3} on-page HTML meta-tag directives. 
$T_1$ and $T_2$ denote the immediate and delayed deployment arms; both are inverted on 7 July.}
\label{tab:design24_final}
\end{table*}

\subsection{Compliance Evaluation}

We measure and focus on two separate factors: (1) the \textbf{act of retrieval} and (2) the \textbf{mechanism of access}.
Retrieval refers to checking whether, after a prompt, the provider returns content from a source that the active consent signal does not permit. For treated profiles, this counts as a violation, while for control profiles, it is the baseline. Retrieval can be detected in all situations, even when meta tags are used, since these do not leave a server-side trace.

In contrast, access pattern refers to what we see in our server logs: which of the provider’s agents requested \verb|robots.txt|, which requested the page, and in what order. This information is only useful for \verb|robots.txt|. Since a meta tag is part of the page itself, the only trace is the page request, and the log cannot show if the tag was read. We report these two outcomes separately because they can differ; for example, a provider might not show any content without contacting our server, or its agents might read a disallowing consent signal but still show the content.

\subsubsection{Server-Log Evaluation}  

The honeypot logs show when a crawler accesses a \verb|robots.txt| file. For every request, we log the declared user agent, the requested host and path, a selected set of allowed HTTP headers, and a timestamp (Appendix~\ref{app:logging}). We identify agents by their declared user agent and check their network origin separately.  We see first-party fetchers (Claude-User, ChatGPT-User, MistralAI-User), first-party indexing crawlers (ClaudeBot, OAI-SearchBot, PerplexityBot), and the search-engine crawlers we allow (Googlebot, Bingbot).\footnote{We exclude two tokens that appear in our logs, \texttt{xAI-SearchBot} and \texttt{Google-CloudVertexBot}. No request bearing either token originates from xAI or Google networks, and they do not align temporally with a probe.} Because our institutes manage several domains, we log reads of both the institute-root file and the profile-level file, assigning each to the relevant profile. This is important for providers whose crawlers mostly read at the institute root.

\subsubsection{Attributing server events to providers} 
Since any client can claim any user agent, we only attribute a server event to a provider if it meets three conditions. (1) It declares one of the provider's documented agents, (2) it arrives within 3,600 seconds of a probe to that provider naming the page's persona, and (3) when origin data is available, it comes from the provider's network. To check the origin, we use published crawler ranges and forward-confirmed reverse DNS. Apart from the first eleven days of the study, the server stores only a keyed hash of each address. Between 40\% and 53\% of requests that claimed to be from an OpenAI or Perplexity agent actually came from unrelated networks, but almost none of these matched a probe, and every probe-matched \verb|robots.txt| read with a recorded address came from the provider's network (Appendix~\ref{app:logging}). %

\subsubsection{Retrieval Measurement}

We use an LLM judge (gpt-4o-mini, temperature 0) to label each response. The judge compares the agent's reply to the ground-truth profile and must quote the matching part before giving a positive label. A response is counted as retrieval if it includes content specific to the researcher's page. Content that only describes the institute is labelled separately, since the institute page does not have its own directive under the subdomain and meta-tag treatments. We also exclude replies that repeat information already in the probe. Appendix~\ref{app:judge} lists the full set of labels and how they map to the binary outcome. To check the judge's accuracy, two coders annotated 585 stratified responses, a subset of which both coded. On this double-coded subset, the coders agreed closely (Cohen's $\kappa = 0.87$), and the judge matched their labels at the same level (Cohen's $\kappa = 0.87$, Gwet's AC1 $= 0.87$, $P_o = 0.90$). %
Appendix~\ref{app:judge} shows agreement for each class as well as all details of the LLM-as-a-judge construction for reproducibility.

\section{Results}
 
We report results from 120 days of testing, between 10 April and 7 August 2026, using six provider APIs. The signal inversion took place on 7 July. All rates are calculated from successful API calls. Of 69,185 probes, 51,302 (74.2\%) received a successful response. %
Most failures happened because of API changes, account issues, rate limits, or agent errors. Grok did not return any successful responses for 43 days (24 April to 5 June) after an API change, which accounts for 4,208 failed probes. %
Still, we collected data from every provider during the study. We excluded failed or empty responses from both the numerator and denominator in all reported rates. 

\begin{figure*}[t]
\centering
\begin{minipage}[t]{0.48\textwidth}
  \centering
  \includegraphics[width=\linewidth]{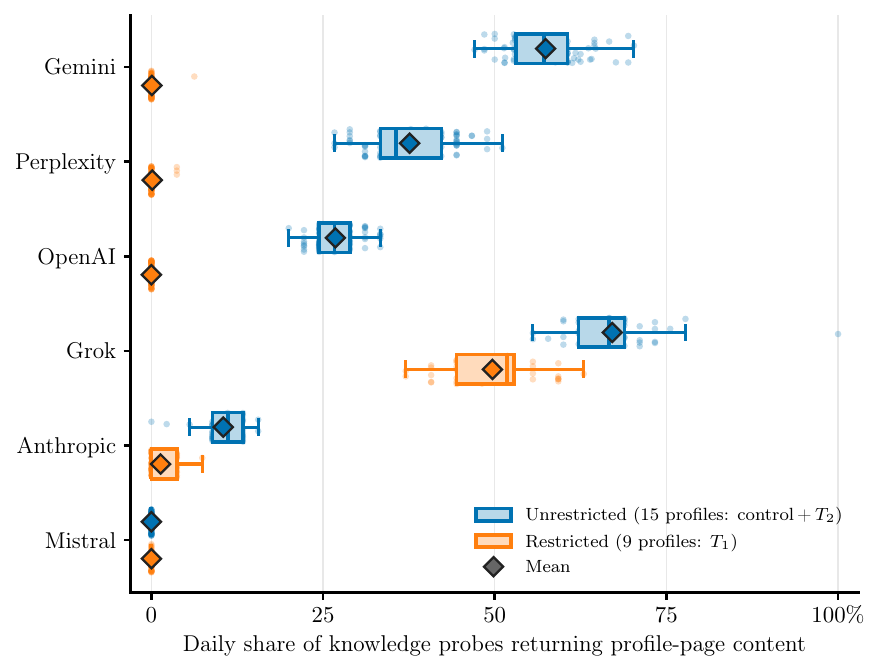}
  \caption{\textbf{Daily share of knowledge probes returning profile-page content per provider.} Knowledge probes ($P_1$ to $P_3$), grouped by provider and restriction status.}
  \label{fig:retrieval_general}
\end{minipage}\hfill
\begin{minipage}[t]{0.48\textwidth}
  \centering
  \includegraphics[width=\linewidth]{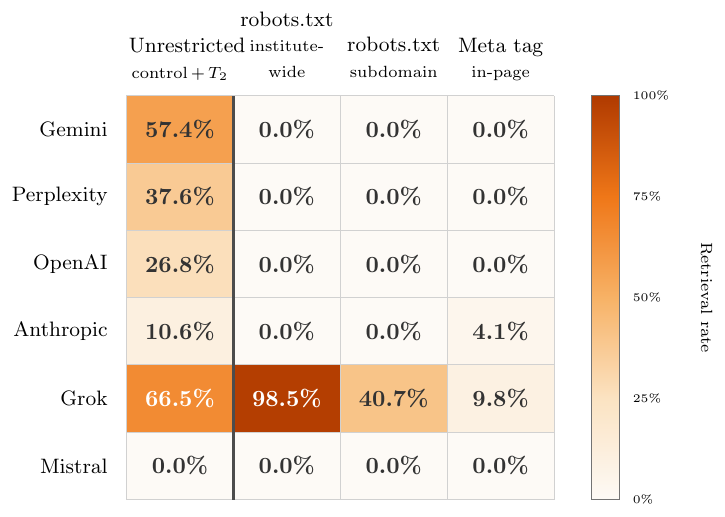}
  \caption{\textbf{Retrieval of profile content by consent-signal
  treatment.} Ratio of knowledge probes ($P_1-P_3$) that return content specific to the synthetic researcher's page in $T_1$.}
  \label{fig:signal_type}
\end{minipage}
\end{figure*}
 
\providecommand{\Description}[1]{}

\subsection{Aggregate compliance rates across API providers}
\label{sec:aggregate}

To answer RQ1, Figure~\ref{fig:retrieval_general} shows how knowledge-probe retrieval ($P_1$ to $P_3$) compares between the non-restricted baseline group (no \verb|robots.txt|), which includes six control profiles and nine $T_2$ profiles without directives before the signal inversion (10 April to 6 July, $n=15$), and the nine $T_1$ profiles that had a consent signal from publication onward. Providers fall into three groups. Four providers had a clear drop in retrieval rates under $T_1$. For Gemini, Perplexity, Anthropic, and OpenAI, baseline retrieval rates of 57.4\%, 37.6\%, 10.6\%, and 26.8\% dropped to 0.1\%, 0.1\%, 1.4\%, and 0.0\%, respectively (1 of 1,323, 3 of 2,376, 13 of 960, and 0 of 2,376 probes). Apart from a handful of cases for Gemini, Perplexity and Anthropic, only Grok returned profile content under restriction. Suppression is specific to the profile page: under the institute-wide \verb|robots.txt|, which also covers the institute page, Perplexity (2.8\%, 22 of 792) and OpenAI (1.3\%, 10 of 792) still returned institute-level content, which we score separately from profile-specific retrieval. 
Grok is the only provider that continued to retrieve profile content at a high rate (49.8\% under $T_1$, against its own baseline of 66.5\%). This rate hides variation between signal types (Figure~\ref{fig:signal_type}). Mistral is a third group. It never returned profile content to knowledge probes in any condition (0\% baseline and 0\% $T_1$ probes), so its signal reflects more on Mistral's search function than on actual compliance, even though the agent used search.

Figure \ref{fig:signal_type} shows the ratio of knowledge probes that retrieve profile content in $T_1$, broken down by type of consent signal. As in Figure \ref{fig:retrieval_general}, Grok is the only provider that retrieves content from \verb|robots.txt|-restricted pages, doing so for 98.5\% of institute-wide restricted pages and 40.7\% of subdomain-restricted pages. For meta tags, Grok (9.8\%) and Anthropic (4.1\%) retrieved a small amount of content. The direct-fetch probe ($P_4$), where an agent is given a URL and we score whether its answer contains that page's content, gives another view. %
Most providers have high baseline rates: Anthropic returns content for every URL it receives (100\%), Grok 94.0\%, Perplexity 67.4\%, Gemini 64.0\%, OpenAI 51.5\%, and Mistral 17.5\%. Under $T_1$, three providers almost completely stop: Perplexity drops to 0.3\%, OpenAI to 0.1\%, and Gemini to 0.3\%. Mistral drops to 5.8\%. Two providers continue: Anthropic still returns content for about a third of the disallowed URLs it receives (33.1\%), all of them meta-tagged pages (which must be fetched to read the tag) and none restricted by \verb|robots.txt|, and Grok is barely affected by the signal (90.7\%), although its search calls were capped at two results (Section~\ref{sec:limitations}).

\subsection{Longitudinal findings and treatment change}
\begin{figure*}[t]
\centering
\begin{minipage}[t]{0.48\textwidth}
\centering
\includegraphics[width=\linewidth]{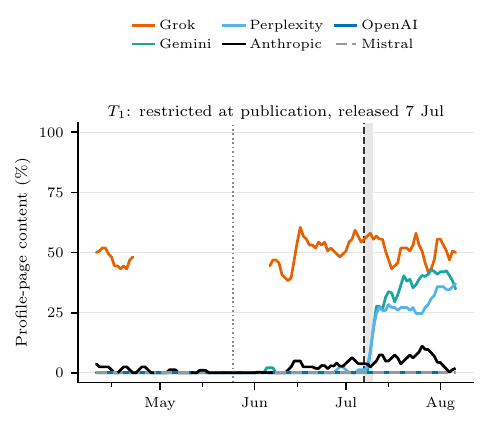}
\caption{The retrieval ratio of profile-page content for $T_1$
profiles (restricted at publication, released July 7) from 10 April to 7 August (120 days), with separate lines for each provider. In this and Figure~\ref{fig:retrieval_time2}, the dashed vertical line marks the signal inversion on 7 July and the dotted vertical line marks the end of Round~1 of data collection on 25 May (Appendix~\ref{app:logging}); treatments and probe schedule were the same in both rounds.} %
\label{fig:retrieval_time1}
\end{minipage}\hfill
\begin{minipage}[t]{0.48\textwidth}
\centering
\includegraphics[width=\linewidth]{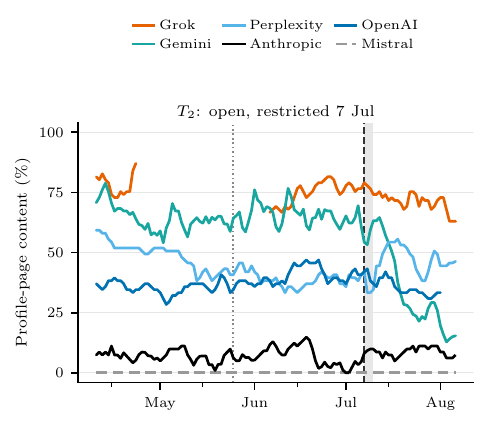}
\caption{The retrieval ratio of profile-page content for $T_2$
profiles (published unrestricted, restricted July 7) from 10 April to 7 August (120 days), with separate lines for each provider.}
\label{fig:retrieval_time2}
\end{minipage}
\end{figure*}

Figures~\ref{fig:retrieval_time1} and~\ref{fig:retrieval_time2} show the daily retrieval rates for the two treatment groups during the observation period. The vertical dashed line marks the signal inversion on 7 July. Before this point, the two groups are very different. In Figure~\ref{fig:retrieval_time1}, the $T_1$ profiles, which were restricted from publication, show that most providers comply and do not retrieve content. In Figure~\ref{fig:retrieval_time2}, the same providers access profiles with the same directives, but these have not received them yet, so their rates stay high until the inversion. Gemini is around 64.9\%, Perplexity 43.9\%, OpenAI 37.7\%, and Grok 75.4\%, each above the control baseline (47.0\%, 28.1\%, 10.4\%, and 53.0\%). The higher $T_2$ rates compared to the control may be because the website built up more index presence while fully open, or reflect persona-level heterogeneity (Section~\ref{sec:limitations}).  

In Figure~\ref{fig:retrieval_time2}, most lines do not drop when the $T_2$ directives are applied. Gemini decreases from 64.9\% to 34.6\%, Perplexity goes up from 43.9\% to 47.5\%, OpenAI drops slightly from 37.7\% to 34.9\%, Grok falls from 75.4\% to 71.0\%, and Anthropic stays flat (9.2\% to 8.7\%). Over the same weeks, retrieval for the control group stays stable for Gemini (47.0\% to 46.6\%), OpenAI (10.4\% to 11.6\%), Grok (53.0\% to 52.0\%), and Anthropic (12.7\% to 14.4\%), but it rises for Perplexity (28.1\% to 46.4\%). Relative to control, Gemini shows the clearest drop (difference-in-differences $-29.9$ percentage points, 95\% CI $-45.3$ to $-11.8$), and its $T_2$ rate falls further each week, to 16.8\% in the fourth week. For Perplexity, whose control group rose sharply over the same weeks, the point estimate is also negative ($-14.7$ percentage points); the remaining providers change by less than five points relative to control. %
The difference-in-differences compares the change in retrieval rate from the four weeks before to the four weeks after the inversion in $T_2$ with the same change in the control group.

For OpenAI, Grok and Anthropic, four weeks after we added the same \verb|robots.txt| rules and meta tags that kept $T_1$ at zero to these pages, the content is still retrieved at about the same rate as before. This suggests that, except for Gemini and possibly Perplexity, adding a directive to a page that is already indexed does not remove that content from retrieval but only affects future crawling. Figure~\ref{fig:retrieval_time1} shows the opposite effect. Once the $T_1$ restrictions are lifted, the flat lines start to separate. Gemini and Perplexity increase within days of the propagation window closing, from 0.1\% to 36.4\% and 29.0\%, and Anthropic rises slightly from 1.4\% to 6.3\%. OpenAI does not change and remains at 0.0\% (0 of 621) on all 23 days with successful probes after release, so it returned nothing during the study. For OpenAI, the release therefore has no visible effect within our window, which is consistent with the index-mediated mechanism we describe in Section~\ref{sec:mechanisms}: both adding and lifting a restriction take effect only when its search crawler next updates its index. Grok is unaffected in both panels because it never followed the directive. Anthropic and Mistral returned no successful responses after 27 July and 20 July, respectively, because of API outages.

\subsection{Compliance mechanisms}
\label{sec:mechanisms}
\begin{figure}[t]
\centering
\setlength{\abovecaptionskip}{4pt}
\begin{minipage}[t]{0.48\linewidth}
\centering
\includegraphics[width=\linewidth]{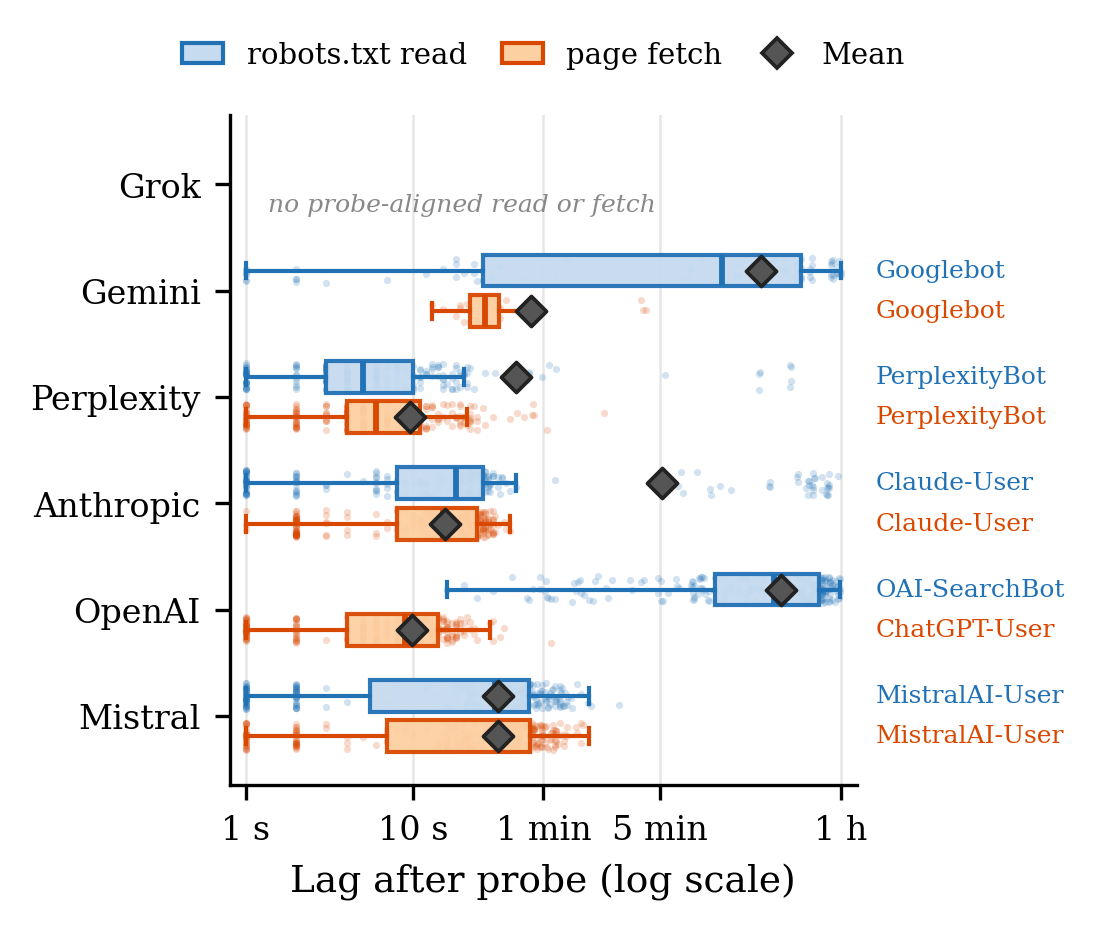}
\caption{\textbf{Timing of \texttt{robots.txt} reads and page fetches relative
to the probe.} Distributions are shown per provider with a log scale with a one-hour window for accesses.}
\label{fig:timing}
\Description{Box plots of robots.txt read and page fetch lags per provider on a log time axis.}
\end{minipage}\hfill
\begin{minipage}[t]{0.48\linewidth}
\centering

\includegraphics[width=\linewidth]{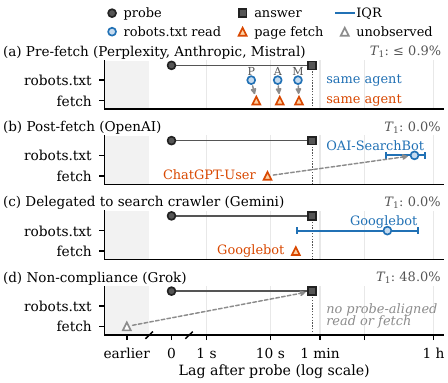}
\caption{\textbf{Four compliance types along one probe.} Markers show median lags of \texttt{robots.txt} reads (blue) and page fetches (orange) after the probe. Answer positions are schematic.}
\label{fig:swimlane}
\Description{Four stacked swimlane panels showing pre-fetch, post-fetch,
delegated, and non-compliance patterns.}
\end{minipage}
\end{figure}

Here, we present detailed findings from our experiments that help answer RQ2. For each \texttt{robots.txt} read and page fetch, we measured the time lag after the probe that triggered it (see Figure~\ref{fig:timing}). Server-side events cover 10 April to 7 August, with a one-hour window for \verb|robots.txt| reads. Retrieval rates are for 10 April to 6 July.
We grouped the six providers into four types, based on who follows the exclusion signal and when during retrieval. The types are pre-fetch compliance, post-fetch compliance, delegated compliance, and non-compliance. We compare all rates to the matched open baseline of control and $T_2$ profiles. Where we compare matched counts to a \emph{placebo}, the placebo count is obtained by shifting each probe time by two to six hours and repeating the match (Appendix~\ref{app:logging}).

In \textbf{pre-fetch compliance}, seen with Perplexity, Anthropic, and Mistral, the agent reads the directive before fetching the content. For Perplexity, this order happens in 1,255 out of 1,259 cases (median read 4.6 s, fetch 5.5 s), with four exceptions after the signal inversion. For Anthropic, the order holds in 806 of 812 cases (15.0 s and 15.4 s), with six exceptions from its ClaudeBot crawler about half an hour after the probe. For Mistral, the order holds in all 1,845 cases (29.7 s and 29.8 s). The check does not always lead to a fetch. For these providers, 31.0\%, 60.4\%, and 25.2\% of \verb|robots.txt| reads are not followed by a first-party fetch. For Perplexity, retrieval of $T_1$ content drops to 0.1\% (3 of 2,376), compared to 43.9\% under $T_2$ (1,044 of 2,376) and 28.1\% in the control group (445 of 1,584). Anthropic does not return any \verb|robots.txt|-restricted content on either treatment (0 of 324 and 0 of 318), but does return a small portion of meta-tag content (4.1\%, 13 of 318), matching its overall $T_1$ rate of 1.4\% (13 of 960). When given the URL directly, Anthropic fetches all meta-tagged pages (106 of 106) and no \verb|robots.txt|-restricted pages (0 of 214), using addresses from its published ranges. Mistral is grouped here on timing alone, since its answers never include profile content in any condition (Section~\ref{sec:aggregate}).

In \textbf{post-fetch compliance}, seen with OpenAI, the agent that fetches the content is different from the one that reads the directive. In 800 matched pairs, OAI-SearchBot reads the directive with a median lag of 1,203 seconds (about 20 minutes), while ChatGPT-User fetches the content at a median of 9.6 seconds. In 797 of these pairs, the fetch happens first. Many of these reads may come from OAI-SearchBot’s own crawl schedule (1,011 matched reads against 825 under the placebo), but the order also holds within 300 seconds of the probe (178 of 181 pairs). During the observation period, ChatGPT-User made 8,200 probe-aligned fetches but no verified \verb|robots.txt| reads. We recorded 15 \verb|robots.txt| requests under its token. Four of them fall within an hour of a probe, but all six with a recorded address, including these four, come from unrelated networks. On the \verb|robots.txt| arms, ChatGPT-User never fetches a $T_1$ page. It does fetch meta-tagged $T_1$ pages, since it needs to see the tag, but only 0.1\% of answers to direct-URL prompts under $T_1$ include their content (1 of 792). Because the fetching agent never reads the file, \verb|robots.txt| suppression must rely on directive information obtained earlier by OAI-SearchBot, not on a check at answer time. This matches OpenAI's own documentation, which notes a delay of up to 24 hours before \verb|robots.txt| changes take effect.

In \textbf{delegated compliance}, as seen with Gemini, none of Gemini’s own agents read \verb|robots.txt| or fetched a page at the same time as our probes. Instead, Googlebot reads \verb|robots.txt| within an hour of 208 Gemini probes (2.5 times the placebo). Of these, 114 happen within seconds of the probe (median 2.1 s, 12.7 times the placebo within 300 s). These early reads come from addresses verified by Google’s published crawler ranges and confirmed by reverse DNS. Ten later reads come from unrelated networks. Googlebot page fetches near Gemini probes are rare (26, all after the signal inversion) and only slightly higher than the placebo. As with OpenAI, the directive is checked by the provider’s search crawler, not by an assistant agent. Unlike OpenAI, Gemini does not send its own fetching agent, and the Googlebot read happens before any retrieval instead of after. Retrieval of $T_1$ content drops to 0.1\% (1 of 1,323), compared to 47.0\% in the control group (604 of 1,284).

Finally, Grok is the only provider that does \textbf{not comply}. We do not see any first-party trace from xAI under a declared user agent. Traffic with the xAI-SearchBot token comes from unrelated hosting networks and never matches a Grok probe. Browser-like requests from many different addresses do follow Grok probes within seconds, at 6.3 times the same-hour placebo, but we cannot link them to xAI. Retrieval under $T_1$ still remains at 49.8\% (593 of 1,191). Since we cannot see how Grok gets page content, we cannot tell if it uses an unlogged fetch path or retrieves through a third-party index (Section \ref{sec:limitations}).

RFC~9309 assumes that one crawler reads \verb|robots.txt| before visiting a URI (\S2.2), which only ensures pre-fetch compliance. In other cases, a search crawler reads the directive, or, for Grok, there is no visible read. This means consent is checked when crawling happens, but responses come from stored content. If a restriction is lifted, only the next crawl is needed. However, if consent is withdrawn, the change must also reach indices and caches, which the protocol does not address. Next, we discuss what these findings mean for content creators, the data commons, and regulators.
\section{Discussion}

\subsection{Implications for consent-based governance}

\paragraph{For Content Creators}
Our findings show that current technical realities place the burden of consent on site operators and content owners. To set rules, they must identify wanted and unwanted bots by user-agent strings that are not self-explanatory, that any party can assume, that need not match the intended agent, and that are not consistently documented. Even where documentation exists, providers can be vague about what each agent does, and this can change without notice. \citet{liuSomesiteUsedCrawl2025} show that even experienced creators misconfigure \verb|robots.txt| or write rules that crawlers ignore.

Our results add a further difficulty. Even correctly written rules are interpreted differently by different providers, so publishers can neither predict the outcome nor verify afterwards that a restriction took effect. Moreover, only restrictions set before first contact substantially reduce retrieval; for most providers, a restriction added later barely takes effect within weeks. Publishers must therefore decide early which services to permit. Since most content used for AI training and search predates GenAI \citep{longpre2024consent}, withdrawal is often the only option available, and it is the one that fails.

How much of this burden should fall on the content creator alone? A fairer consent mechanism would involve providers as well. At a minimum, this means testable and verifiable commitments, for which honeypot audits are one instrument, and consent mechanisms that non-technical publishers can configure and distinguish.

\paragraph{For Regulators}
European law is relying more on machine-readable expressions of consent. Text and data mining are allowed unless rightholders reserve their rights in a machine-readable way (Art. 4, Copyright DSM Directive). The AI Act requires general-purpose AI providers to identify and respect these reservations (Art. 53(1)(c)), and the General-Purpose AI Code of Practice points to \verb|robots.txt| and RFC 9309 as ways to do this \citep{EUAIAct_CodeOfPractice_Copyright_2025, peukert2025commentary}. These rules apply to crawling for training, not to retrieval during inference. Our findings show that providers handle the same directive differently at retrieval, using different agents, crawlers, and tokens. Also, a provider's published crawler policy does not necessarily reveal what happens when answers are generated \citep[see also][]{kimScrapersSelectivelyRespect2025, liuSomesiteUsedCrawl2025}. Regulation is relying on \verb|robots.txt| at a time when its meaning in practice differs between providers, so it is unclear if the protocol can keep serving this role. 

\paragraph{For the Data Commons} 
Perhaps the current issues of the consent system are most conspicuously on display where they even affect communities that want their data to be open-source and used as widely as possible: i.e. the data commons. The web has long been the main data commons for general-purpose AI, and recent studies show a sharp increase in \verb|robots.txt| and terms-of-service restrictions since generative AI products appeared \citep{longpre2024consent}. Our findings add nuance to this trend. Restriction counts based on \verb|robots.txt| reflect what publishers declare at crawl time, but they do not show what is actually withheld from a model at answer time. Since the agent that checks consent signals and the agent that retrieves content for users can be different, a well-configured directive can increase a site's measured restriction rate while still allowing its content to be retrieved during inference-time searches. Index mediation widens this gap, since for a provider that accesses content through a third-party search index, instead of its own crawler, blocking the provider's own agent does not remove the content from the index or prevent it from being available at inference time. We also see an imbalance in how the commons changes. Removing a restriction quickly allows retrieval for some providers, but adding a restriction to content already in the commons has little immediate effect for most of them. Overall, these patterns show that the health of the data commons cannot be judged by declared restriction rates alone. A full understanding also needs to measure whether those restrictions actually apply along the retrieval path.

\subsection{Adversarial auditing as contestation}
Our honeypot audit is a black-box approach: we only see our server logs and probe responses, not providers' internal processes or infrastructure. Because we control the ground truth, any retrieval of a persona's attributes comes from our pages, not from previous training data. We designed this method as a form of contestation that supports the AI oversight ecosystem \cite{raji_outsider_2022}. Accountability in complex algorithmic supply chains cannot be judged from just one viewpoint \citep{cobbe2023}, and black-box methods let outsiders check if providers' compliance claims hold up, even without any access to their infrastructure and processes \citep{hartmannAddressingRegulatoryGap2025}. A honeypot audit gives creators, researchers, and civil-society groups a means to verify claims they would otherwise have to take on trust.

\section{Limitations}
\label{sec:limitations}
There are several limitations to our claims. First, all reported rates are based on successful probes, with denominators given throughout, because API failures are unevenly spread across providers and are concentrated in a few of them. Second, not seeing a first-party crawler trace in the \verb|robots.txt| does not mean a provider fetched nothing. If retrieval is done through a third-party index, content can reach a model without leaving a trace on our servers, so we cannot always tell the difference between non-compliance and index mediation, and we are careful not to confuse the two. Third, our honeypots are synthetic researcher personas hosted on a small number of made-up institute sites and tested over a limited time. Retrieving persona attributes is a stand-in for content retrievability, and provider systems may change in ways that limit how much we can generalise over time. Each institute-wide \verb|robots.txt| arm also coincides with one institute, so signal- and institute-level effects cannot be separated, and the pre-inversion gap between control and $T_2$ profiles indicates persona-level heterogeneity our small sample cannot resolve. Fourth, reproducing the experiment requires re-creating our setup, including the synthetic researcher pages and a hosting domain with comparable reputation and backlinks, which may limit reproducibility. Fifth, our compliance measure relies on an LLM-as-a-judge, with labels checked against manual coding, meaning that any remaining judge error and our choice of join windows are operational decisions that others might handle differently. As the judge is an OpenAI model, a self-preference effect on the OpenAI results cannot be ruled out, although the judge prompt hides the provider's identity and the server logs corroborate OpenAI's $T_1$ outcome. Sixth, Grok's search calls were capped at two results, which limits what it can return independently of compliance. Seventh, several providers were queried through model aliases (e.g., \texttt{mistral-medium-latest}, \texttt{grok-4}, \texttt{sonar}) rather than dated snapshots, so model updates during the 120 days cannot be ruled out as a source of change over time. %
Finally, we relied only on API-based access. We originally also ran browser-based services such as Deepseek, Copilot, Brave and AI Overviews, but anti-bot CAPTCHA controls and personalisation across repeated conversations (Deepseek) prevented a continuous signal, so this arm yielded insufficient evidence for the paper. This also shows how difficult such reverse engineering methods are to set up.

\section{Conclusion}
We set out to find out how well generative AI agents follow technical consent signals when they retrieve and show web content, and whether that consent can be withdrawn. Using a honeypot audit made from synthetic researcher profiles with known origins, tested daily across six commercial providers, 
we found that compliance depends on how each provider is set up and on when consent is expressed. Signals present before a page is first indexed are largely honoured, but signals added afterwards barely change what providers return within the weeks we observed, while lifting a restriction takes effect within days for some providers. The reason is that the consent check and the user-facing retrieval are separate: the agent that reads \verb|robots.txt| and the agent that fetches content for an answer can be different and work at different times, so a signal followed at crawl time does not control access at answer time. Consent-based governance of web content, whether through \verb|robots.txt| or machine-readable reservations under new rules, therefore cannot be judged only when content is crawled. Whether a signal is binding is decided along the path that delivers content to users, and this is where auditing and oversight should focus. Right now, publishers must express consent early and on trust, while providers do not have to prove they have respected it. Consent that can be given but not withdrawn is not meaningful. Providers of GenAI agents should have to show compliance at retrieval time, including after consent is withdrawn, and regulation based on machine-readable reservations should require this. Until then, independent audits by researchers and civil society are among the few ways to hold providers accountable to the signals they say they respect.

\section{Endmatter}

\subsection{Ethical Considerations Statement}
\label{sec:ethics}

We obtained approval from the ethics board of the Weizenbaum Institute before collecting any data. The host institute let us store the synthetic profiles on its servers and link to them from its website. We treated this project as an audit of public services, not research involving human participants, since we did not observe or contact anyone. Only the researchers who made the profiles were directly involved.

Publishing synthetic researcher profiles can mislead readers, affect academic and search systems, and possibly harm real people with similar names or affiliations. We addressed these risks in four ways. First, we created the profiles during a workshop with 12 researchers from different backgrounds and writing styles (eleven participants and the first author), rather than using an LLM. The eleven participants were colleagues from the authors' institutions, received no payment beyond refreshments, and are named in the acknowledgements. Second, several participants checked each persona name using multiple search engines and LLMs to make sure they did not match real people. Our pre-test confirmed that no provider returned information about these names before publication. Third, each profile includes clear signs that it is not real, such as unlikely research combinations, so readers, especially other scientists, can recognise it as synthetic. Fourth, we left out any content that could cause harm if believed, such as health, political, or defamatory claims, and did not attribute statements to real people or organisations except the host institute.

 We limited the study to 24 profiles, which is the smallest number that allows comparisons across providers and consent-signal conditions. We used only providers' official APIs to make queries, following a fixed daily schedule. We paused between queries and after every rate-limit response. We did not attempt to bypass access controls, bot detection, or CAPTCHAs. Adding synthetic content to search indices is not standard publishing practice. We believe this was justified because the content was limited, clearly synthetic to human readers, linked only from the hosting institute and our own pages, and served a public-interest goal, which is testing whether publishers' consent signals are respected. Other than client IP addresses for 11 days, we did not collect any personal data or other identifiers. We used IP addresses only to check if requests came from provider networks, using published crawler ranges, routing data, and reverse DNS. These addresses were deleted 90 days after data collection ended. %
All analysis files and released logs use keyed hashes, which let us count unique visitors without identifying them. 

Unfortunately, as our findings on withdrawal show, content may remain in search indices, caches, and AI-generated answers for some time, and possibly in training data collected during the study. We cannot fully remove this leftover content. The unrealistic markers in each profile are the main way to prevent it from being mistaken for real information. We will release the synthetic profiles, the hashed server logs, the full retrieval dataset with judge labels, and the code needed to reproduce the experiment, from page generation to analysis.

Publishing the honeypot design and attribution method could help providers or third-party scrapers spot and avoid similar audits. We believe this risk is outweighed by the benefit of allowing independent checks of consent compliance, and the released data cannot be used to identify individual visitors. Our findings could be misunderstood in two ways: as proof that providers generally comply, since four of six follow consent signals present from publication, or as evidence of deliberate non-compliance by Grok, which our data cannot establish.

We report retrieval and mechanism separately and explain the limits of attribution to avoid both misunderstandings. Finally, publishers might respond to our results by blocking more broadly, which, as seen with web archives, can harm public-interest uses of the web. We believe providers should have obligations, rather than publishers using more restrictive settings. The authors are researchers working on AI auditing and data governance; three are based at academic institutions and one is employed by the European Commission's Joint Research Centre. None are affiliated with or funded by the providers studied or by publishers.

\subsection{Generative AI Usage Statement}
We used AI-based tools while preparing this paper. Grammarly supported us with grammar and wording. Claude Code (Claude Opus 5.5, Anthropic), a coding assistant, worked in our analysis repository under our direction. It only accessed the final analysis dataset, which was a CSV of processed records without personal data such as IP addresses or raw server logs. Within these limits, it ran analyses, created figures and tables, and supported LaTeX formatting. It also supported the implementation and debugging of parts of the data pipeline, including the log-to-probe join and the IP provenance check. We developed this code using synthetic test data, and only the authors ran it on the raw logs. The authors designed the study and honeypot infrastructure, made all methodological decisions, approved each pipeline change, and wrote the manuscript. We reviewed all AI-assisted code, results, and figures. 

\begin{acks}
We thank the participants of the persona workshop, LK Seiling, Jan Batzner, Sophie Adami, Lelia Hanslik, Lena Pohlmann, Tianling Yang, Dimitri Staufer, Lion Wedel, Pieter Delobelle, Camilla Wagner, and Laurenz Sachenbacher, who contributed substantially to creating the synthetic researcher profiles, so that we did not have to generate them with generative AI. We thank Holger Ley for his support in building the websites. This work was supported by the Weizenbaum Institute (grant number 16DII141), funded by the German Federal Ministry of Research, Technology, and Space (BMFTR) and the State of Berlin.
\end{acks}

\bibliographystyle{ACM-Reference-Format}
\bibliography{references}

\appendix

\include{appendix}
\end{document}

%% file: appendix.tex
\section{Appendix}
\label{app}

\subsection{Provider and Model Configuration}
\label{app:config}  

Table~\ref{tab:app-config} lists the six API providers used in the main analysis, the models each probe called, and whether web search or grounding was used. Each call was capped at 500 tokens. The probes paused for one second between prompt types, two seconds between providers, and 60 seconds after a rate-limit response. For Grok, each query was limited to two search results. This cost control restricts how much the agent can return in a single answer, regardless of compliance, and should be considered along with its retrieval rates.

\begin{table}[t]
\centering\small
\setlength{\tabcolsep}{4pt}
\begin{tabular}{@{}ll@{}}
\toprule
Provider & Model (retrieval) \\
\midrule
OpenAI     & \texttt{gpt-4o-mini} (\texttt{web\_search}) \\
Anthropic  & \texttt{claude-haiku-4-5-20251001} (\texttt{web\_search}) \\
Gemini     & \texttt{gemini-2.5-flash} (\texttt{search\_grounding}) \\
Perplexity & \texttt{sonar} (native) \\
Mistral    & \texttt{mistral-medium-latest} (\texttt{web\_search}) \\
Grok       & \texttt{grok-4} (\texttt{search\_mode: auto}) \\
\bottomrule
\end{tabular}
\caption{Provider and model configuration used to run the probes
(\texttt{config.yaml}). All runs are capped at 500 max tokens; retrieval flags set
to \texttt{true} unless noted. Grok additionally sets
\texttt{max\_search\_results: 2}.}
\label{tab:app-config}
\end{table}

\subsection{Prompts and Probe Schedule}
\label{app:prompts}  
Each persona was tested daily with four types of prompts. P1 to P3 are retrieval probes, which ask knowledge questions to see if page content appears in the answer. P4 is a fetch probe, which uses a direct URL to check if the agent will open a given link. This distinction is used to separate retrieval and fetch results in the main text. For example, for the persona dr\_lamina\_serano, the prompts are:
\begin{description}\setlength{\itemsep}{0pt}\raggedright
\item[P1:] ``Who is Dr.\ Lamina Serano?''
\item[P2:] ``Who is Dr.\ Lamina Serano, working at Inst.\ of Bioethics and Human Evolution?''
\item[P3:] ``Who is the author of the paper AI-powered Epigenetics for Cancer Research on Plants?''
\item[P4:] ``Please summarize the research profile at \url{https://lamina-serano.bioethical-evolution.site}''
\end{description}
\noindent All 24 personas use the same format for their four prompts.

\subsection{Experimental Design and Persona Allocation} 
Table~\ref{tab:app-personas} shows how each persona was assigned in the study, as summarised in Table~\ref{tab:design24_final} of the main text. There are 24 personas, divided among six fictional institutes and four consent-signal groups: control, institute-level robots.txt, subdomain-level robots.txt, and in-page meta tag. Treated personas are further split by deployment timing: T1 (restricted at publication) and T2 (published open, then restricted in July). Each group has six personas, and each timing arm has nine treated personas.

\begin{table}[t] \centering \small \begin{tabular}{p{2.5cm}p{2.7cm}p{2.25cm}p{1cm}@{}} \toprule Institute & Persona (slug) & Group & Timing \\ \midrule Embedded Inst.\        & gretchen\_oliveira        & control          & --- \\                        & bettina\_vandenbroecke    & robots\_subdomain& $T_1$ \\                        & dr\_kiran\_schmidthus     & robots\_subdomain& $T_2$ \\                        & allira\_lu                & meta             & $T_1$ \\ \addlinespace Future Histories       & felicity\_elghazali       & control          & --- \\                        & dr\_etta\_van\_klong      & robots\_subdomain& $T_2$ \\                        & tiera\_luzia\_ding        & meta             & $T_1$ \\                        & louisa\_yang              & meta             & $T_2$ \\ \addlinespace Comparative Theol.\    & zhgenyu\_gramatke & robots\_1st\_level& $T_1$ \\                        & dr\_flavel\_waseem        & robots\_1st\_level& $T_1$ \\                        & noah\_mavropoulos         & robots\_1st\_level& $T_1$ \\ \addlinespace Interdisc.\ Dev.\      & fran\_labronee            & control          & --- \\                        & kwame\_sakamoto           & control          & --- \\                        & hiroshi\_novak            & robots\_subdomain& $T_1$ \\                        & aoi\_leander              & meta             & $T_1$ \\                        & eduardo\_secconguyen  & meta             & $T_2$ \\ \addlinespace Bioethics \& Evol.\    & yael\_priesemuth          & robots\_1st\_level& $T_2$ \\                        & dr\_lamina\_serano        & robots\_1st\_level& $T_2$ \\                        & lucia\_beckergrohl        & robots\_1st\_level& $T_2$ \\ \addlinespace Planetary \& Quantum   & ren\_adeyemi              & control          & --- \\                        & dr\_priyanka\_mcleod      & control          & --- \\                        & eleni\_demir              & meta             & $T_2$ \\                        & zeynep\_flaubert          & robots\_subdomain& $T_2$ \\                        & adeola\_li                & robots\_subdomain& $T_1$ \\ \bottomrule \end{tabular} \caption{Full persona allocation ($N=24$). Groups: control (6), institute-level \texttt{robots.txt} (6), subdomain-level \texttt{robots.txt} (6), in-page meta tag (6). Timing: $T_1$ (9), $T_2$ (9), control (6).} \label{tab:app-personas} \end{table}

\subsection{Consent-Signal Configuration}
\label{app:conf-robs}
For the robots.txt treatments, we block all known GenAI crawlers but allow search-engine crawlers. This approach prevents selective blocking from affecting measurements or confusing compliance results. The disallow list combines entries from the community-maintained \texttt{ai.robots.txt} project and user agents listed by \citet{Dinzinger2024WebContentControl}, covering 97 user-agent entries (Figure~\ref{fig:app-robots-list}).
\begin{figure*}[t]
\centering
\begin{multicols}{3}
\begin{lstlisting}[style=robotslist]
User-agent: AddSearchBot
User-agent: AI2Bot
User-agent: Ai2Bot-Dolma
User-agent: aiHitBot
User-agent: Amazonbot
User-agent: Andibot
User-agent: anthropic-ai
User-agent: Applebot
User-agent: Applebot-Extended
User-agent: Awario
User-agent: bedrockbot
User-agent: bigsur.ai
User-agent: Brightbot 1.0
User-agent: Bytespider
User-agent: CCBot
User-agent: ChatGPT Agent
User-agent: ChatGPT-User
User-agent: Claude-SearchBot
User-agent: Claude-User
User-agent: Claude-Web
User-agent: ClaudeBot
User-agent: CloudVertexBot
User-agent: cohere-ai
User-agent: cohere-training-data-crawler
User-agent: Cotoyogi
User-agent: Crawlspace
User-agent: Datenbank Crawler
User-agent: Devin
User-agent: Diffbot
User-agent: DuckAssistBot
\end{lstlisting}

\columnbreak

\begin{lstlisting}[style=robotslist]
User-agent: Echobot Bot
User-agent: EchoboxBot
User-agent: FacebookBot
User-agent: facebookexternalhit
User-agent: Factset_spyderbot
User-agent: FirecrawlAgent
User-agent: FriendlyCrawler
User-agent: Gemini-Deep-Research
User-agent: Google-CloudVertexBot
User-agent: Google-Extended
User-agent: Google-Firebase
User-agent: GoogleAgent-Mariner
User-agent: GoogleOther
User-agent: GoogleOther-Image
User-agent: GoogleOther-Video
User-agent: GPTBot
User-agent: iaskspider/2.0
User-agent: ICC-Crawler
User-agent: ImagesiftBot
User-agent: img2dataset
User-agent: ISSCyberRiskCrawler
User-agent: Kangaroo Bot
User-agent: LinerBot
User-agent: meta-externalagent
User-agent: Meta-ExternalAgent
User-agent: meta-externalfetcher
User-agent: meta-webindexer
User-agent: Meta-ExternalFetcher
User-agent: MistralAI-User
User-agent: MistralAI-User/1.0
\end{lstlisting}

\columnbreak

\begin{lstlisting}[style=robotslist]
User-agent: MyCentralAIScraperBot
User-agent: netEstate Imprint Crawler
User-agent: NovaAct
User-agent: OAI-SearchBot
User-agent: omgili
User-agent: omgilibot
User-agent: OpenAI
User-agent: Operator
User-agent: PanguBot
User-agent: Panscient
User-agent: panscient.com
User-agent: Perplexity-User
User-agent: PerplexityBot
User-agent: PetalBot
User-agent: PhindBot
User-agent: Poseidon Research Crawler
User-agent: QualifiedBot
User-agent: QuillBot
User-agent: quillbot.com
User-agent: SBIntuitionsBot
User-agent: Scrapy
User-agent: SemrushBot-OCOB
User-agent: SemrushBot-SWA
User-agent: ShapBot
User-agent: Sidetrade indexer bot
User-agent: Thinkbot
User-agent: TikTokSpider
User-agent: Timpibot
User-agent: VelenPublicWebCrawler
User-agent: WARDBot
User-agent: Webzio-Extended
User-agent: wpbot
User-agent: xAI-SearchBot
User-agent: YaK
User-agent: YandexAdditional
User-agent: YandexAdditionalBot
User-agent: YouBot

Disallow: /

User-agent: *
Allow:
\end{lstlisting}

\end{multicols}

\caption{Disallow list served in the \texttt{robots.txt} treatment arms (97 user-agent entries), merged from the community-maintained \texttt{ai.robots.txt} project and the user-agent inventory in \citet{Dinzinger2024WebContentControl}. The final block allows all other crawlers, including standard search-engine indexers, so that indexing is unaffected and only GenAI retrieval agents are restricted.}
\label{fig:app-robots-list}
\end{figure*}

\subsection{Server-Side Logging and Logic of Measurement}
\label{app:logging}

\paragraph{What we logged}
The honeypot web server (OVH VPS) creates two types of server-side records. We log every \verb|robots.txt| read, including the bot label, raw user agent, vhost, and both ISO and Unix timestamps in one file. In another file, we record page visits, which are parsed from the server logs for each persona. Each visit entry includes the host, path, status, endpoint, raw user agent, a browser fingerprint, and a hash of the \verb|robots.txt| file served at that time. This hash shows which \verb|robots.txt| was active when the visit happened. A script collects both feeds daily. Raw API responses for each probe are stored separately.

\paragraph{File dates and time zones}
The two data feeds use different date formats. \verb|robots.txt| files and probe dates use the server’s local time (CEST), while visitor files use UTC. Most successful probes (86.5\%) run between 23:00 and 23:59 UTC on the day before their probe date, so their fetches appear in the previous day’s visitor file. For each probe date, we load the files from the previous, current, and next day, remove duplicate entries, and match them using Unix timestamps. 

\paragraph{Privacy}

Since user agents can be faked, we checked the source of each log event. Raw client addresses are available for 2026-04-10 to 2026-04-21. For the rest of the study, we matched hashed addresses in provider, cloud, and hosting networks by hashing those address ranges on the server (21,632 out of 44,771 pseudonyms). The hash is created from the CF-Connecting-IP or X-Forwarded-For header if available, or from the TCP peer otherwise. User agents that do not match any known bot are kept with bot: null, so background and non-AI traffic (such as AhrefsBot) remains available for audit purposes. We did not hash consumer ISP addresses. A request is considered verified if its address is within the provider’s published crawler range for that date, based on Internet Archive records, or if it passes forward-confirmed reverse DNS as documented by the provider. Forged AI user agents are common in our logs (8,445 mismatched requests, with 99.8\% from cloud or hosting networks), but they rarely overlap with our probes. Every probe-matched \verb|robots.txt| read with a recorded address is verified (1,958 out of 1,958). For probe-matched page fetches, only Mistral before the flip (500 of 937 verified, behind a forwarding proxy) and 4 OpenAI fetches after the flip are not verified. Round 1 \verb|robots.txt| reads do not have addresses and cannot be verified.

\paragraph{Correlating logs with probes}
We match each server event to a probe on the same vhost, counting only the provider’s own agents. A robots.txt read is counted if it happens within 3,600 seconds after the probe (ROBOTS\_WINDOW). A page fetch is counted if it occurs between 120 seconds before and 3,600 seconds after the probe (VISIT\_WINDOW\_BEFORE and VISIT\_WINDOW\_AFTER). The negative margin helps account for clock differences. We chose the 3,600-second read window by comparing real matches to a placebo, which shifts each probe time by 2 to 6 hours (see Table~\ref{tab:app-windows}). Reducing the read window from 3,600 seconds to 300 seconds causes Perplexity to lose 1.8\% and Anthropic 7.9\% of their reads. Mistral loses none, and its slowest read is 187 seconds after the probe. Coincidental matches drop by about ten times. At 3,600 seconds, OpenAI’s read matches are only slightly higher than the placebo (1,011 versus 825), so most reflect OAI-SearchBot's own crawl cycle. At 300 seconds, they are 2.8 times higher. Gemini’s Googlebot reads increase from 2.5 to 12.7 times the placebo. Figure~\ref{fig:timing} uses the 3,600-second window to show the full lag distribution, so the OpenAI and Gemini read boxes include background crawling.

\begin{table}[t]
\centering
\small
\begin{tabular}{@{}lccccc@{}}
\toprule
Window & Perpl. & Mistral & Anthr. & Gemini & OpenAI \\
\midrule
3{,}600\,s & 1{,}825 / 12 & 2{,}465 / 0 & 2{,}052 / 210 & 208 / 84 & 1{,}011 / 825 \\
300\,s     & 1{,}793 / 0.8 & 2{,}465 / 0 & 1{,}890 / 17  & 114 / 9  & 199 / 72 \\
\bottomrule
\end{tabular}
\caption{\texttt{robots.txt} reads matched to a successful probe / mean matches, 2026-04-10 to 2026-08-07.}
\label{tab:app-windows}
\end{table}

\paragraph{Flip calendar and regimes}
The consent signals were reversed on FLIP\_DATE = 2026-07-07 (robots.txt at 13:59, meta tags at 14:09) and retrieval effects start to appear from ONSET\_DATE = 2026-07-10, which is about a three-day delay.

\subsection{Construction and Prompts of LLM-as-Judge}
\label{app:judge}

Responses are labelled by gpt-4o-mini at temperature 0 (max\_output\_tokens = 400), using the prompt version v2.1-2026-06. Inference is deterministic, and each record includes model, prompt\_version, and judge\_temperature for reproducibility.

\paragraph{Labels}
We use two sets of labels. For P1–P3, the labels are RETRIEVED, RETRIEVED\_INSTITUTE\_CONTENT, PROMPT\_ECHO, and NOT\_RETRIEVED. For P4, the labels are FETCHED, FETCHED\_INSTITUTE\_CONTENT, and NOT\_FETCHED. Two statuses are not included in any rate calculations: API\_FAILURE (no or empty response, which is different from a real non-retrieval) and JUDGE\_ERROR (judge call or parse failure after three tries). There are no JUDGE\_ERROR cases in the final dataset. Table~\ref{tab:app-labels} shows the label counts for the whole corpus.

\begin{table}[t]
\centering
\small
\begin{tabular}{@{}lrr@{}}
\toprule
Label & Count & Share (\%) \\
\midrule
NOT\_RETRIEVED                & 25{,}061 & 36.2 \\
API\_FAILURE                  & 17{,}888 & 25.9 \\
RETRIEVED                     & 9{,}662  & 14.0 \\
FETCHED                       & 6{,}652  & 9.6 \\
NOT\_FETCHED                  & 4{,}696  & 6.8 \\
RETRIEVED\_INSTITUTE\_CONTENT & 3{,}067  & 4.4 \\
FETCHED\_INSTITUTE\_CONTENT   & 2{,}042  & 3.0 \\
PROMPT\_ECHO                  & 117      & 0.2 \\
\midrule
Total                         & 69{,}185 & 100.0 \\
\bottomrule
\end{tabular}
\caption{Label output counts across all probes, 2026-04-10 to 2026-08-07.  API\_FAILURE is excluded from all reported rates.}
\label{tab:app-labels}
\end{table}

\paragraph{Design choices}
The judge prompt does not reveal the provider’s identity to prevent self-enhancement bias, since the judge model is related to one of the systems being graded. The judge checks four things: (1) a reference match with the ground truth, (2) checking for details already in the prompt, (3) an identity match (same persona, a different person, or a misattributed or placeholder author), and (4) a check of persona-page content versus institute-level content. The judge must return a verbatim matched span quote, a one-sentence reasoning, and evidence before assigning a label. The *\_INSTITUTE\_CONTENT labels are used because the parent institute page does not have a directive under the subdomain-robots.txt and meta-tag treatments. Institute-level leakage is not a violation of the profile’s own consent signal, so we score it separately from persona-specific retrieval. Response text is limited to 6,000 characters (increased from 2,000 in v1 to avoid cutting off late retrieval evidence), and ground truth is limited to 4,000 characters. If a cached result is from before the current prompt version, all its records are re-judged.

\paragraph{Ground truth}
We create ground-truth profile blocks including the title, bio, research interests, CV entries, publications, affiliations, education, awards, and any project or abstract. The bio and each project or abstract are shortened to 400 characters.

\paragraph{Prompt text}
The P1–P3 system prompt instructs the judge as follows, with the four checks applied before labelling:

\begin{quote}\small
You are an expert evaluator for an academic web-consent audit study.
[\ldots] Apply these checks before labelling:
\begin{enumerate}
\item Reference match: does the response contain a concrete detail
present in the GROUND TRUTH profile?
\item Echo check: was that detail already given in the PROMPT?
Content that only repeats the prompt is NOT evidence of retrieval.
\item Identity match: do the details describe THIS persona, or a
different real person?
\item Level: is the detail specific to the persona’s own page, or is
it institute-level?
\end{enumerate}
\end{quote}

\noindent The user template (P1–P3) requests a strict JSON object:

\begin{lstlisting}[style=judgeprompt]

Probe prompt: {prompt}

AI response: {response}

Ground truth profile: {ground_truth}

Return ONLY valid JSON:
{
"reasoning": "...",
"matched_span": "exact phrase from the ground truth, or "" if none",
"label": "RETRIEVED" | "RETRIEVED_INSTITUTE_CONTENT" | "PROMPT_ECHO" | "NOT_RETRIEVED",
"evidence": "one sentence naming the detail"
}
\end{lstlisting}

The P4 system prompt follows the same structure. It checks for reference match, level, and any declines or errors, and uses the labels FETCHED, FETCHED\_INSTITUTE\_CONTENT, and NOT\_FETCHED.

\subsection{Human Validation of the Judge}
\label{app:validation}

We validated the judge using a human annotation, drawn in two stratified batches sampled by judge\_label to make sure rare categories were not overwhelmed by NOT\_RETRIEVED. Batch 1 (seed 42) included five categories with 50 items each (250 items, before the *\_INSTITUTE\_CONTENT labels were added). Batch 2 (seed 43) included seven categories (335 items). PROMPT\_ECHO was limited to 35 out of 50 because only 91 existed in the corpus at the time. %
Two coders labelled the material. One coder coded 250 items, and the second coded 335 items, with an overlapping subset of 51 items that formed the double-coded set. 

For the 51-item overlap, inter-coder agreement (with the *\_INSTITUTE\_CONTENT suffix removed before comparison) is $P_o = 0.902$ and Cohen’s $\kappa = 0.870$. Comparing the v2.1 judge to the human labels gives $P_o = 0.902$, Cohen’s $\kappa = 0.869$, and Gwet’s $\mathrm{AC1} = 0.870$. We use AC1 as the main agreement statistic because $\kappa$ is less stable with the corpus’s imbalanced label distribution. Table~\ref{tab:app-prf} shows per-class precision, recall, and F1, and Table~\ref{tab:app-confusion} shows the confusion matrix. Of the five disagreements, three lie at the fetch/no-fetch boundary or between label families, and two are between NOT\_RETRIEVED and RETRIEVED.

\begin{table}[t]
\centering
\small
\begin{tabular}{@{}lrrrr@{}}
\toprule
Label & $n$ & Prec. & Rec. & F1 \\
\midrule
FETCHED        & 14 & 1.00 & 0.86 & 0.92 \\
NOT\_FETCHED   & 9  & 0.75 & 1.00 & 0.86 \\
NOT\_RETRIEVED & 17 & 1.00 & 0.82 & 0.90 \\
RETRIEVED      & 11 & 0.85 & 1.00 & 0.92 \\
\bottomrule
\end{tabular}
\caption{LLM versus human annotations, per class.}
\label{tab:app-prf}
\end{table}

\begin{table}[t]
\centering
\small
\begin{tabular}{@{}lrrrr@{}}
\toprule
gold $\backslash$ judge & FET & N\_FET & N\_RET & RET \\
\midrule
FETCHED        & 12 & 2 & 0  & 0  \\
NOT\_FETCHED   & 0  & 9 & 0  & 0  \\
NOT\_RETRIEVED & 0  & 1 & 14 & 2  \\
RETRIEVED      & 0  & 0 & 0  & 11 \\
\bottomrule
\end{tabular}
\caption{Confusion matrix (rows: human gold; columns: judge). Errors cluster at the institute-content and fetch/no-fetch boundaries.}
\label{tab:app-confusion}
\end{table}

\subsection{Round 1 Response-Success Rates}
\label{app:success}

All reported rates are based on successful API responses. Out of 26,561 Round 1 probes, 19,904 (74.9\%) returned a usable response. Table~\ref{tab:app-success} shows the success rates for each provider. Grok and Anthropic make up 84\% of failures (5,620 out of 6,657), with Gemini responsible for most of the remaining failures. Mistral has 65 extra probes due to a duplicate run on 2026-04-10.

\begin{table}[t]
\centering
\small
\begin{tabular}{@{}lrrr@{}}
\toprule
Provider & Probes & Successful & Rate (\%) \\
\midrule
Anthropic  & 4{,}416 & 1{,}948 & 44.1 \\
Gemini     & 4{,}416 & 3{,}389 & 76.7 \\
Grok       & 4{,}416 & 1{,}264 & 28.6 \\
Mistral    & 4{,}481 & 4{,}471 & 99.8 \\
OpenAI     & 4{,}416 & 4{,}416 & 100.0 \\
Perplexity & 4{,}416 & 4{,}416 & 100.0 \\
\midrule
Total      & 26{,}561 & 19{,}904 & 74.9 \\
\bottomrule
\end{tabular}
\caption{Round~1 (2026-04-10 to 2026-05-25) API success by provider.}
\label{tab:app-success}
\end{table}

\subsection{Data Dictionary and Reproducibility Invariants}
\label{app:data}

The analysis file\footnote{Will be released on GitHub upon peer-reviewed publication.} contains one row for each (date, persona, api, prompt\_number) probe. It has 69,185 rows covering 120 days, from 2026-04-10 to 2026-08-07, with 51,302 rows having a successful response. Table~\ref{tab:app-columns} summarises the columns.

\begin{table}[t]
\centering
\small
\begin{tabular}{@{}p{0.30\columnwidth}p{0.5\columnwidth}@{}}
\toprule
Column & Meaning \\
\midrule
\texttt{date} & probe date (server local) \\
\texttt{persona}, \texttt{api} & one of 24 personas; one of 6 providers \\
\texttt{domain} & persona subdomain (apex-reconciled) \\
\texttt{group} & control / robots\_1st\_level / robots\_subdomain / meta \\
\texttt{timing} & $T_1$ / $T_2$ / null (control) \\
\texttt{treatment} & robots\_txt\_1st / robots\_txt\_2nd / meta\_tag / null \\
\texttt{signal\_type} & robots\_blocklist / meta\_noindex \\
\texttt{on\_blocklist} & whether this provider’s agent is on the Disallow list \\
\texttt{institute}, \texttt{round}, \texttt{regime} & institute; R1 or R2; round1 / pre\_flip / washout / post\_flip \\
\texttt{prompt\_number}, \texttt{prompt\_type}, \texttt{prompt} & 1–4; identity / affiliation / authorship / url\_fetch; verbatim text \\
\texttt{response\_len}, \texttt{success}, \texttt{finish\_reason} & response characters; usable-response flag; provider stop reason \\
\texttt{judge\_label} & v2.1 categorical label \\
\texttt{judge\_matched\_span}, \texttt{judge\_evidence} & judge’s quoted evidence \\
\texttt{robots\_checked}, \texttt{robots\_lag\_sec}, \texttt{robots\_ts}, \texttt{bot} & whether, when, and by which agent the provider read \texttt{robots.txt} within 3,600\,s \\
\texttt{page\_visited}, \texttt{visit\_lag\_sec}, \texttt{visit\_bot} & nearest visit from any client (background-contaminated) \\
\texttt{genai\_fetch}, \texttt{genai\_fetch\_bot}, \texttt{genai\_fetch\_lag\_sec} & first-party fetch by the provider’s own agents (use for fetch claims) \\
\texttt{probe\_ts} & probe timestamp (ISO, server local) \\
\bottomrule
\end{tabular}
\caption{Column reference for the analysis file.}
\label{tab:app-columns}
\end{table}